\documentclass[letterpaper]{article}
\usepackage[preprint]{aaai2027}
\usepackage[hyphens]{url}
\usepackage{graphicx}
\usepackage{natbib}
\usepackage{caption}
\usepackage{booktabs}
\usepackage{amsmath}

\title{What Must an Agent Remember to Undo Its Work?}

\author{
    Tianyi Huang\textsuperscript{\rm 1,\rm 2}\corresponding,
    Christopher Gao\textsuperscript{\rm 2},
    Suri Li\textsuperscript{\rm 2},
    Derek Li\textsuperscript{\rm 2},
    Jason Li\textsuperscript{\rm 2}
}

\affiliations{
    \textsuperscript{\rm 1}Ryquo\\
    \textsuperscript{\rm 2}App-In Club\\
    tianyi@ryquo.com,
    \{chris.gao, suri.li, derek.li, jason.li\}@appinclub.org
}

\begin{document}
\maketitle

\begin{abstract}
An agent can execute every edit correctly and still lack the information to undo one. A formula and a fixed number can display the same value until an earlier change is reversed. For each edit, the agent records which operations fit the observed change and any additional examples. To undo an edit, it replays the later requests using those alternatives and returns a repair only if every replay yields the same workbook. On 32 held-out histories generated by a large language model, this rule produced 19 exact repairs, compared with 5 when each later edit required a unique operation. Both rules used the same confirmed edits and simulated user replies and deferred the remaining cases. A collaborator can thus take back one decision without reconstructing the intent behind every edit that followed.
\end{abstract}

\section{Introduction}
An agent updates a shared workbook. Several requests later, a user asks it to withdraw one of its earlier edits. Restoring the version just before that edit would also discard the work done since. Selective undo keeps the surviving edits and applies them to the state that remains. In an editor or a database, the commands to replay may already be available \citep{myers2015selective,arab2017historical}. For a language agent, several commands may explain the same observed edit yet produce different results when replayed.

\begin{figure}[t]
\centering
\includegraphics[width=\columnwidth]{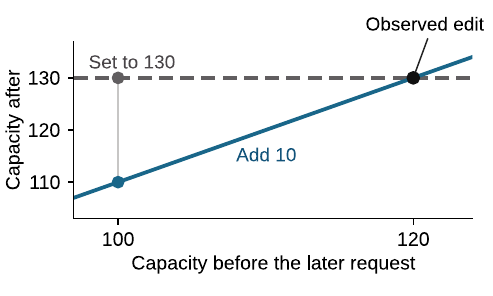}
\caption{At a capacity of 120 seats, adding ten and setting capacity to 130 give the same result. At the original capacity of 100, they yield 110 and 130.}
\label{fig:capacity}
\end{figure}

Consider a room whose capacity rises from 100 to 120 seats. A colleague then enters 130. Adding ten seats and setting the capacity to 130 fit the second write equally well. Withdrawing the earlier increase separates them. Adding ten leaves 110 seats. A fixed assignment leaves 130 (Figure~\ref{fig:capacity}). The original workbook was correct under either reading. Inspecting it more carefully cannot recover a distinction it never recorded.

The agent can ask the colleague what they would enter if the room held 127 seats. An answer of 137 supports adding ten, while 130 supports a fixed assignment. It can ask when the colleague signs off on the edit, before anyone knows which change will be withdrawn. Some withdrawals need no such answer. Undoing a change to the room label leaves the capacity at 120, so either operation still gives 130. Even when the operations diverge, a later edit may erase the difference.

For each edit, the agent records the request, the operations that fit its worked examples, and the examples themselves. We call this record the edit journal. Building on methods that retain programs consistent with examples \citep{lau2003version}, the agent replays the later edits under the retained operations. It returns a repair when every replay produces the same final workbook. That agreement can be misleading if the journal has missed a plausible operation.

With the same evidence, requiring agreement on the final workbook recovered 19 of 32 held-out withdrawals, compared with five when each command had to be unique. We then examine what evidence to retain. A formula may record a dependency invisible in the displayed value, while a worked example can distinguish operations that the original edit left open.

\section{When Does a Record Determine a Repair?}
\label{sec:method}

Consider a workbook with confirmed states $s_0,\ldots,s_T$. Each edit follows a request about that workbook. An interpretation of that request is an executable operation $f_t$. We fix the order of requests and any external inputs. Given these inputs, each operation deterministically returns a workbook or an undefined outcome $\bot$. For instance, copying a named row becomes undefined if withdrawing the row's insertion removes it. We take $f_t(\bot)=\bot$ because the repair must execute every surviving request, even if a later assignment would overwrite its result.

\paragraph{The target of undo.}
Withdrawing edit $j$ restores its input $s_{j-1}$ and replays the later requests. Let $H$ denote a fully specified history, including its initial state, the requests, their interpretations, and the original observations and sign-off exchanges. With $s_t=f_t(s_{t-1})$ on the original execution, withdrawal yields
\begin{equation}
R_j(H)=(f_T\circ\cdots\circ f_{j+1})(s_{j-1}).
\label{eq:withdrawal}
\end{equation}
An empty suffix leaves $s_{j-1}$ unchanged. For an observed interaction, consider the nonempty set of fully specified histories consistent with the evidence and the user's requirements. A withdrawal has a uniquely determined repair if they all yield the same defined final workbook. This is the target we score in the primary evaluation. A user can also explicitly delegate a choice among outcomes, which we evaluate separately.

\paragraph{What must be distinguishable?}
Suppose the journal must support any withdrawal in a set $J$. Let $r(H)$ denote everything available at recovery other than the withdrawal index, including any accessible snapshots. The record determines the outcome of every $j\in J$, including undefined execution, precisely when
\begin{equation}
r(H)=r(H')\ \Longrightarrow\ R_j(H)\simeq R_j(H')\qquad (\forall j\in J).
\label{eq:record}
\end{equation}
Here $\simeq$ means equality of the observable results, with $\bot$ equal only to itself. The condition applies to every pair of admissible histories $H,H'$ on which these withdrawals are available. If they share a record but differ on one withdrawal, any procedure sees identical input for two different correct outputs. Under the uniform distribution on this pair, even a randomized procedure returns the correct outcome for that withdrawal with probability at most $1/2$. Conversely, if the condition holds, each record and index specify one common outcome, which defines a recovery function. A transcript, an executable journal, or a table of withdrawal outcomes can each suffice if it preserves these distinctions. A coarser record can still settle particular withdrawals. The test below identifies them among the interpretations the agent can execute.

\section{Recording and Replaying an Edit}
\label{sec:journal}
\paragraph{Constructing the journal.}
For each original edit, the agent has the request and the workbooks before and after it. It considers executable operations that could explain the change. In the typed workbook study, an operation grammar defines the commands the agent can execute. These include assignment, arithmetic, bounds, and copying a source cell. They can target rows by name, a threshold, or rank. A language model can also propose a command from the request and the current workbook. A request to impose a ceiling of 25 supplies a parameter invisible in the observed write when the cell already contains 23.

Let $F_t$ be the proposed operations for edit $t$, and let $D_t$ contain the original input--output pair and any additional worked examples with a definite answer. The retained operations are
\begin{equation}
C_t=\{f\in F_t\mid f(x)\simeq y\ \text{for every }(x,y)\in D_t\}.
\label{eq:filter}
\end{equation}
The multi-edit study compares complete ordered workbooks. Native spreadsheet examples compare the values in their annotated target ranges. A candidate that passes these checks can still misinterpret the request. A definite answer may specify that execution is undefined. An answer that leaves a choice unspecified supplies no new pair. We retain the actual question input and reply, so an operation discovered later can be checked against the same evidence as the original candidates.

\begin{figure*}[t]
\centering
\includegraphics[width=\textwidth]{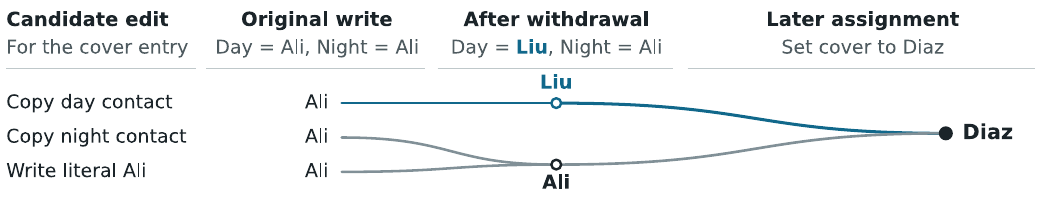}
\caption{Three operations fit the original cover entry. After withdrawal they yield two possible contacts, Liu and Ali. The later assignment to Diaz makes the workbooks identical.}
\label{fig:undo-replay}
\end{figure*}

\paragraph{Choosing a worked example.}
At sign-off the typed system tests a finite set of hypothetical variations of the current workbook. Its candidate menu $M_t$ contains up to 18 operations that fit the original write. On input $z$, let $n_v(z)$ count the operations in $M_t$ with observable outcome $v$, including $\bot$. We select an available $z$ that maximizes
\begin{equation}
|M_t|^2-\sum_v n_v(z)^2.
\label{eq:probe}
\end{equation}
This counts ordered pairs of operations that predict different answers. If no input separates a pair, the agent skips the question. The arithmetic study also tests a binary question that seeks a balanced split on whether the leading candidate's prediction is correct. In the capacity example, a definite reply at 127 distinguishes the two proposed rules and hence their predictions at 100.

\paragraph{Deciding whether to interrupt.}
A question is worth considering when its answer could matter to some withdrawal of an earlier edit. At edit $t$, let $S_j$ contain the states reachable just before $t$ under the menus retained at sign-off, had earlier edit $j$ been withdrawn. For a possible answer $a$ on the chosen hypothetical input, write $M_{t,a}$ for the operations predicting that answer. The revised states immediately after edit $t$ would be
\begin{equation}
S_j(a)=\{f(w)\mid w\in S_j,\ f\in M_{t,a}\}.
\label{eq:questiongate}
\end{equation}
If every supported answer gives the same set of reachable states for each earlier withdrawal, the system skips the question. Otherwise it asks, retaining the operations compatible with a definite reply. It also asks when the state budget prevents the comparison for an otherwise informative question. This decision uses only the observed prefix and the current menu. A later edit may still erase a difference that was consequential at sign-off.

\paragraph{Replaying the alternatives.}
For withdrawal $j$, start with $W_j=\{s_{j-1}\}$. The reachable outcomes include $\bot$ whenever some sequence becomes undefined. Each surviving edit updates this set according to
\begin{equation}
W_t=\{f(w)\mid w\in W_{t-1},\ f\in C_t\},\qquad t>j.
\label{eq:reachable}
\end{equation}
Commit when $W_T$ is nonempty and all its members agree on one defined workbook. Each step extends every reachable prefix by every retained operation. When enumeration completes, induction on the surviving edits gives exactly the outcomes of the retained operation sequences. In Figure~\ref{fig:undo-replay}, three compatible operations yield two intermediate workbooks and the next request brings them back to one. Once two paths reach the same intermediate state, later operations need run only once on that state. Each step therefore takes at most $|W_{t-1}|\,|C_t|$ operation executions. We preserve row order and numeric types that later operations can inspect. At the end we compare row order, field names and cell values, treating equal integers and floats alike and distinguishing Booleans from numbers. Enumeration defers if a step exceeds 2,048 distinct states.

Agreement justifies a repair if the candidate sequences cover every outcome allowed by the user's requirements, including undefined execution. Missing a possible outcome can create false agreement. Conversely, combining per-edit candidates can include a sequence that the user would never authorize jointly and prevent a valid repair. With fixed candidates, a unique operation at each step implies a unique sequence of intermediate workbooks, which in turn implies a unique final workbook. All three require successful execution.

\paragraph{Using the original request.}
At recovery the verifier tests a larger set than the one used to design the questions. It enumerates candidate explanations of the original writes, adds operations proposed from the wording and checks the language model's direct command. All must fit the stored examples. In a further variant a deterministic parser proposes readings of the request. When the model command corroborates a compatible parse, we retain all compatible parses. Explicit wording may also constrain an individual field, such as the target row or a numerical bound. We intersect the restrictions when both apply. A disjunction detected in the request or a reply that leaves the choice unspecified disables these restrictions. In this variant replay uses the restricted sets in Equation~\ref{eq:reachable}. Its coverage condition applies to the candidates that remain after filtering.

\section{Experimental Design}
\begin{figure}[hbt]
\centering
\includegraphics[width=\columnwidth]{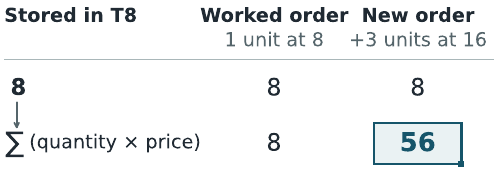}
\caption{Cell T8 displays 8 with either a literal or a formula. Adding three units at 16 each raises only the formula total to 56.}
\label{fig:native-record}
\end{figure}

Our primary test withdraws an edit and scores the entire repaired workbook. Three other settings isolate what the agent can learn from a record. Native spreadsheets expose formula edits invisible in displayed values (Figure~\ref{fig:native-record}). Arithmetic and SQL programs let us vary an input and measure what a simulated reply resolves. Paired report requests distinguish permission to update a value from approval of a fixed value.

For multi-edit histories, an exact repair matches every cell and the row order. Under the primary protocol, returning a workbook is wrong when the target is unresolved or undefined. We count exact repairs, wrong commitments and deferrals separately. Spreadsheet transfer scores all annotated target values on a third workbook. An arithmetic problem counts as exact only if every defined revision is correct. SQL scores each revised query output. Paired comparisons keep related cases together when resampling, including both histories in a test family and both transfer directions for a spreadsheet instruction. We also compare selective policies at the same number of attempts to distinguish withholding a difficult case from correcting it.

\section{Selective Undo in Multi-Edit Histories}
\label{sec:multi-edit}

We first supply the confirmed original writes to isolate recovery from forward execution. A large language model (LLM) generated 80 development histories in 20 workflow families. A separate Codex session with access to the operation grammar generated 32 held-out histories in 16 new families. Each specifies one withdrawal, at least two later edits and executable reference interpretations. These interpretations supply the confirmed writes, simulated replies and evaluation targets. The recovery policies never see the reference operations. Of the 32 test withdrawals, 26 have one defined target, two admit different final workbooks and four make a required operation undefined.

\begin{table}[t]
\centering
\begin{tabular}{@{}lrr@{}}
\toprule
Agreement required & Dev.\ (80) & Test (32) \\
\midrule
One operation at each edit & 14 & 5 \\
One workbook after each edit & 37 & 18 \\
One final workbook & 41 & 19 \\
\quad With request constraints & 45 & 21 \\
\bottomrule
\end{tabular}
\caption{Exact repairs on one withdrawal per history. The first three rules use identical candidates and replies. Each rule deferred its remaining cases.}
\label{tab:finalagreement}
\end{table}

\paragraph{Where the additional repairs come from.}
Allowing different operations to produce the same intermediate workbook accounted for 13 of the 14 additional repairs (Table~\ref{tab:finalagreement}). In a garden register, three plots remained after a registration was withdrawn. Selecting the largest plot, selecting plot~H by name and selecting every plot of area at least nine all marked H alone. Only the fourteenth repair required waiting until the end of the history. There, a later assignment erased a difference between two earlier workbooks (Figure~\ref{fig:undo-replay}).

The 14 gains spanned ten of the 16 held-out families (43.8 percentage points, paired 95\% family-bootstrap interval $[25.0,62.5]$). The verifier could reach all 26 uniquely defined targets and deferred on seven because competing outcomes remained. Removing copy operations turned two deferrals into wrong commitments. Removing floors, which impose a minimum, did the same for a third. In each of those cases the full verifier had represented an alternative outcome and therefore deferred.

\paragraph{What sign-off settles.}
A simulated reply returned the reference interpretations' common outcome on the hypothetical input or left the choice open if they disagreed. Before any reply, only six of the 26 unique targets were the sole reachable outcome. The 62 replies eliminated at least one competing outcome in 18 of the remaining 20 histories. In 13, only the reference target remained. Nine of these repairs needed one reply, three needed two, and one needed three. Across the 26 unique targets, the median number of possible outcomes fell from three to one. The same replies yielded 18 exact repairs on 34 additional withdrawals. Across all 66 withdrawals, the policy recovered 37 workbooks, close to the 37.1 expected from allocating 62 questions uniformly across the 68 eligible opportunities. Asking at all 68 opportunities recovered 40 workbooks. At the matched budget, the choice of when to ask made little difference in aggregate.

\paragraph{Which differences the request resolves.}
The instruction \emph{Revise the Fan quote to forty} changed 30 to 40. Both assignment and a floor of 40 fit the write and the reply. Withdrawal restored the text \emph{pending}, on which the floor was undefined. Both the parser and the model identified an assignment. Applying these request constraints preserved earlier commitments and added two exact repairs on designated withdrawals and four on the other 34. We fixed the checks on development before rescoring the previously examined test histories. The agent then asked one further question on each of three unresolved designated withdrawals. Two simulated replies settled the repair and one left the choice open, raising the assisted count from 21 to 23. Choosing questions for disagreement about the individual edit gave 22 at the same budget.

\paragraph{Starting from the requests.}
Given the current sheet and request, GPT-5.4 mini generated typed commands that reproduced every write in 47 of 80 development and 24 of 32 held-out histories. Choosing from a finite menu completed 19 and zero histories, respectively. Even on those 24 completed test histories, replaying the executed commands gave five wrong repairs (Table~\ref{tab:command-replay}). Checking each command and deferring on unspecified replies yielded 12 exact repairs with no errors. Final agreement recovered 14, rising to 15 with request constraints. Of all 32 test histories, 15 thus had correct forward execution and an exact automatic repair. A further simulated reply raised the assisted count to 16.

\begin{table}[t]
\centering
\setlength{\tabcolsep}{3pt}
\begin{tabular}{@{}lrrrr@{}}
\toprule
& \multicolumn{2}{c}{Dev.\ (47)} & \multicolumn{2}{c}{Test (24)} \\
\cmidrule(lr){2-3}\cmidrule(l){4-5}
Replay policy & Exact & Wrong & Exact & Wrong \\
\midrule
Executed command & 29 & 12 & 15 & 5 \\
Check the command & 27 & 6 & 13 & 2 \\
\quad Defer if unspecified & 25 & 2 & 12 & 0 \\
Final agreement & 27 & 0 & 14 & 0 \\
\quad With request constraints & 30 & 0 & 15 & 0 \\
\bottomrule
\end{tabular}
\caption{Repairs on histories with every original edit executed correctly (47 of 80 development, 24 of 32 test). All rows below the first use the same sign-off replies. Remaining cases were deferred.}
\label{tab:command-replay}
\end{table}

\paragraph{Can one predicted repair be enough?}
On the 80 development histories, choosing the most frequent final workbook from the original 18-option menus gave 44 exact repairs and 16 wrong. Agreement gave 43 exact and four wrong. At 47 attempts each, literal replay, the highest-ranked single operation and agreement made 30, nine and four errors, respectively. These comparisons leave open whether the agent can identify when one chosen sequence is sufficient.

An earlier study tested whether one predicted repair could be accepted selectively. On 48 histories with two withdrawals each, GPT-5.4 mini either saved one operation per edit at sign-off or chose operations at recovery from the same transcript and menus. Both policies recovered 79 workbooks before thresholding, with ten and eleven errors, respectively. We ranked predictions by inverse menu size, support for the next state along the chosen path, or support for the predicted final workbook. The next-state score multiplies the fractions of candidates that give each successive state on the path. Final-output support sums the probability of paths reaching the predicted workbook under independent uniform choices among each edit's candidates, including undefined paths. Both single-operation policies predicted all 24 development withdrawals correctly. For each score we selected the lowest observed threshold maximizing coverage at zero development errors (Table~\ref{tab:matched-commit}).

\begin{table}[t]
\centering
\setlength{\tabcolsep}{3pt}
\begin{tabular}{@{}lcrr@{}}
\toprule
Acceptance score & Threshold & Sign-off & Recovery \\
\midrule
Inverse menu size & $1/4$ & 69 / 6 & 69 / 7 \\
Next-state support & $2/3$ & 70 / 1 & 69 / 2 \\
Final-output support & $2/3$ & 71 / 1 & 71 / 2 \\
\quad Full support & $1$ & 70 / 0 & 70 / 0 \\
\bottomrule
\end{tabular}
\caption{Exact / wrong repairs on 96 test withdrawals. The first three thresholds maximized coverage with zero errors on 24 development withdrawals.}
\label{tab:matched-commit}
\end{table}

\begin{figure}[t]
\centering
\includegraphics[width=\columnwidth]{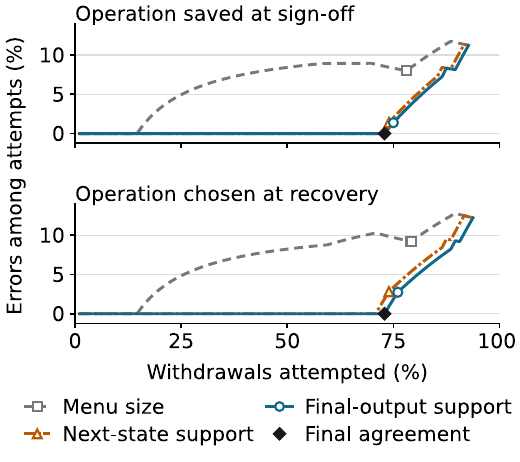}
\caption{Errors among attempted repairs as coverage increases on 96 withdrawals. Curves average over tied rankings. Open markers show development thresholds, and the diamond shows final agreement.}
\label{fig:recovery-coverage}
\end{figure}

Full support gave both policies the same 70 exact commitments as final agreement (Figure~\ref{fig:recovery-coverage}). Every candidate path has positive weight, so support reaches one only when all reach the predicted workbook. At 76 attempts in the broader candidate set, ranking by final-output support yielded one or two errors for saved operations and one to three for operations chosen at recovery, depending on ties. With request constraints, both policies accepted the same 76 exact predictions. The wording changed which predictions they could accept, without changing the predicted values. A transcript preserving the same evidence reproduced all 208 development decisions with the original menus. Caching the menus cost a median of 1,363 additional uncompressed bytes per history. Median recovery took 9.96\,ms when reconstructing the menus, 0.073\,ms with stored menus and 0.070\,ms with a transcript that cached the menus.

\paragraph{Histories generated without the operation grammar.}
On 16 LLM-generated histories, two sets of model-proposed programs each recovered all 14 uniquely defined targets. One program set also made a wrong commitment. The typed verifier recovered one unique target. Two new LLM sessions then generated 32 histories with 110 edits. Two separate sessions of the same model proposed programs from requests and schemas alone, without cell values, original writes or withdrawal positions. With confirmed writes, final agreement recovered 18 of 19 uniquely defined targets. Both sets of programs wrote \emph{Friday} for the remaining target, which required \emph{Fri}. A single-program policy calibrated on the first 16 histories matched all 18 commitments.

Choosing the first executable sequence returned seven more workbooks where possible outcomes differed. Without seeing the predictions, the sessions that generated the histories judged that three withdrawals allowed a choice and four required clarification. At two-thirds support, the policy accepted one delegated choice between equally fast bicycle repairs and deferred on all four requiring clarification. Scoring against one fixed workbook would count a permitted choice as an error whenever the policy chose a different authorized workbook.
\section{When an Edit Leaves the Value Unchanged}
\label{sec:native}
In Figure~\ref{fig:native-record}, the order totals in three cells stay the same when formulas replace fixed numbers. A recorder triggered by changes in displayed value misses all three edits in both demonstrations. On the third input, the quantities change. The formula in \texttt{T8} now gives 56 and the neighboring formulas give 64 and 88. The two completed workbooks already contained the evidence needed to keep the totals current.

SpreadsheetBench supplies multiple worked files per instruction \citep{ma2024spreadsheetbench}. We infer an operation from two input--answer pairs and apply it to the third input, testing one step of selective undo. Exchanging the roles of workbooks 2 and 3 gives 920 transfers from 460 instructions outside the public development sample. All three pairs must have readable target values and at least one displayed value change. We fixed the new rules on public development transfers, although earlier policies had already been scored on these instructions. The evaluation scores normalized target values, rounded to two decimal places for numbers. It does not require recovering the reference formula or matching changes outside the annotated range.

\paragraph{Recording the edit.}
The native recorder detects changes in target cells' types and contents, including formulas. For each record containing a formula write, we test whether one spreadsheet engine reproduces both demonstrated target ranges and executes the record on the new input. We take the first passing result. Fallbacks try structured transformations, lookup rules and, on remaining sheet-level tasks, row operations. A control detects changes by comparing normalized values. At every address detected by both rules, both recorders store the same literal or formula. We hold the executors, candidate order and fallbacks fixed to isolate the choice of which writes enter the record.

\begin{table}[ht]
\centering
\small
\begin{tabular}{@{}lrrr@{}}
\toprule
Replay policy & Exact & Wrong & No output \\
\midrule
One example, original record & 398 & 497 & 25 \\
One example, all fallbacks & 569 & 346 & 5 \\
\midrule
Structured rules & 404 & 63 & 453 \\
Flexible lookup & 422 & 114 & 384 \\
Structured rules, then lookup & 427 & 114 & 379 \\
\midrule
Detect changes in values & 541 & 109 & 270 \\
Detect changes in cell contents & 578 & 92 & 250 \\
\bottomrule
\end{tabular}
\caption{Outcomes on 920 workbook transfers, two per instruction. Exact outputs match all target values. The last two rows differ only in write detection. ``No output'' includes deferrals and execution failures.}
\label{tab:workbook-transfer}
\end{table}

Recording cell contents reproduced all nine targets in the order workbook. Across the 920 transfers, it corrected 23 wrong predictions and filled 18 deferrals exactly, while losing four formerly exact predictions. The net gain over value-based detection was 37 exact outputs ($95\%$ paired instruction-bootstrap interval $[21,54]$), with 17 fewer errors (Table~\ref{tab:workbook-transfer}). Compared with structured rules followed by lookup, the full procedure gained 151 exact outputs ($95\%$ interval $[121,182]$). That comparison adds both native records and row programs. Adding the native stage alone yielded 556 exact and 89 wrong. Row search on the remaining deferrals added 22 exact and three wrong.

\paragraph{What does another demonstration tell us?}
The complete one-example policy tries native writes, then a row program, then a formula-or-literal fallback. Compared with that policy, the two-example policy gained nine exact outputs ($95\%$ interval $[-10,29]$) and made 254 fewer errors. At 670 attempts, ranking one-example predictions by development accuracy gave 102--125 errors across tie orders, compared with 92 for the two-example policy. With downstream fallbacks fixed, using only the first example at the native stage gave 594 exact and 101 wrong. Proposing either record and requiring it to fit both examples gave 578 exact and 92 wrong.

\paragraph{Programs proposed by a coding agent.}
A coding agent wrote and tested a Python program on two completed examples before seeing the third input. After 36 initial instructions, the generated programs gave 68 exact and four wrong outputs on 72 disjoint confirmation instructions. The fixed native rules gave 42 exact and seven wrong. Requiring the program to pass both demonstrations, with native fallback, gave 65 exact and two wrong. One rejected program counted positive survey responses. A category listed question 2 in the input and question 3 in the completed example. Only the response to question 3 was positive. Replaying that observed edit before counting reproduced the demonstrated tally. A retest specified before scoring allowed observed source edits on demonstrations only. It yielded 69 exact, one wrong and two deferrals on the 72 instructions. Across all 108, it preserved the generator's 98 exact outputs and reduced errors from ten to four.
\section{What Can a Second Observation Settle?}
\label{sec:probes}

When a second completed workbook is unavailable, an agent can construct a hypothetical input and ask what should happen. The value of that question depends on the alternatives it separates and the decision the user has authorized.

\paragraph{An input on which programs disagree.}
For each SVAMP arithmetic problem \citep{patel2021svamp}, we use the given alignment of quantities to program inputs and retain expressions reproducing the original answer. We then increase one quantity at a time. Without another example, 841 of 1,000 problems were exact on every defined revision. On 416 problems, a hypothetical input separated the surviving expressions. A simulated yes/no reply about the leading prediction raised exact recovery to 932. A numerical reply from the reference equation raised it to 984. Choosing uniformly among separating inputs with a numerical reply gave 980.4 in expectation. Most of the gain was available once the agent found an input on which two plausible expressions disagreed.

On 941 problems with matched Program of Thoughts samples \citep{chen2023pot}, checking generated programs against the original answer gave 900 exact problems, compared with 792 for the arithmetic grammar. Numerical replies raised these counts to 908 and 928. A reply had fewer opportunities to distinguish generated programs, which disagreed on candidate inputs for 151 problems, compared with 394 for the grammar.

\begin{figure}[ht]
\centering
\includegraphics[width=\columnwidth]{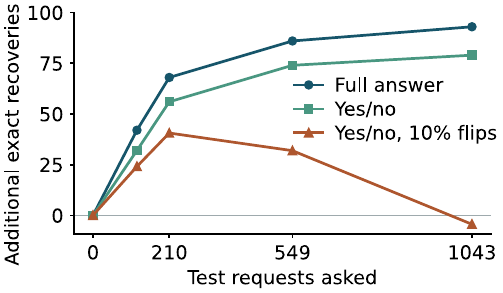}
\caption{Gain in exact WikiSQL outputs over the no-question baseline of 20,025 across both revisions. All curves use the same request order. In the noisy condition, each yes/no reply flips independently with probability 0.1.}
\label{fig:gate}
\end{figure}

\paragraph{A question budget.}
On WikiSQL \citep{zhong2017seq2sql}, we test 10,067 requests that select one column with one or two equality conditions. We evaluate each inferred query on two revised tables. One removes alternating rows. The other is selected to expose disagreements among candidates. Before clarification a whole-query ranker gave 20,025 exact answers out of 20,134. We prioritize requests where the leading query narrowly outscores a rival that answers a diagnostic table differently. A development threshold triggered 210 test questions. Full replies from the reference queries added 68 exact outputs, compared with 8.8 expected from allocating the same question budget uniformly across requests with a separating input. Asking all 2,306 such requests added 97 (Figure~\ref{fig:gate}). These gains include the deliberate stress revision. Question counts measure simulated interruptions under these revisions.

\paragraph{Does the user want the value recomputed?}
On each of 48 tables, three requests shared the same original answer. One authorized a live report, one approved a fixed value, and one left the choice open. Replacing a prompt naming the actions with one asking what should happen if the source changed raised the number of pairs with both explicit choices correct from 14 to 34 for GPT-5.4 mini and from 3 to 21 for nano. With the compiled query held fixed, the number of pairs with both revised values correct rose from 11 to 26 for mini and from 3 to 16 for nano. On the 48 unspecified requests, the second prompt elicited clarification once from mini and never from nano. A system that records only the model's choice can lose whether the user authorized it.
\section{Related Work}
\label{sec:related}

\paragraph{Selective undo and historical replay.}
Removing an action from a shared editor can change the meaning or applicability of later actions \citep{prakash1994undo}. Aquamarine skips a painting command and replays the rest \citep{myers2015selective}. Historical what-if queries do the same for transactional updates, pruning parts of the history that leave the result unchanged \citep{campbell2022historical}. Azurite presents alternative repairs for overlapping code edits \citep{yoon2015selective}. For selective redo, \citet{derthick2000contexts} infer a range from a graphical selection and reapply it in another scenario. Here the ambiguity begins with the original request. A name and a rank can pick out the same row in the observed workbook and different rows after withdrawal. Recovery asks whether the difference survives the rest of the history.

\paragraph{Operations from examples.}
Wrangler records user-selected transformations as reusable scripts \citep{kandel2011wrangler}. Foofah searches for a transformation that reproduces an example output table \citep{jin2017foofah}. SpreadNaLa pairs naturally occurring requests with spreadsheet formulas \citep{schuster2024spreadnala}. SMARTedit applies programs consistent with examples to a new input and collects their resulting states \citep{lau2003version}. Selective undo composes such sets of programs across the requests that survive a withdrawal.

\paragraph{Choosing a distinguishing input.}
\citet{mayer2015interaction} ask for judgments on data the user intends to process. \citet{pasupat2016denotations} ask the same question on altered tables to rule out logical forms that matched the original answer by coincidence. \citet{zhong2020distilled} compare SQL queries on generated databases to detect differences in their outputs. Selective undo introduces a timing decision. The person who requested the edit can answer at sign-off, before anyone knows which part of the history will be withdrawn. Two programs can disagree on a hypothetical input even when the distinction changes no possible repair of the history so far.

\paragraph{When agreement suffices.}
Selective classification can use agreement to decide when to predict \citep{elyaniv2010selective}. Decision-oriented active learning seeks a decision valid for every remaining hypothesis \citep{javdani2014decision}. Certain answers in databases hold across possible completions of incomplete information \citep{libkin2016certain}. For selective undo, the original workbook is observed. The uncertainty concerns which operations to replay, and their consequences can converge after a later edit.

\paragraph{Agents that revise earlier work.}
Regional undo tracks formula references through spreadsheet row and column edits \citep{kawasaki2004regional}. Pista exposes formulas and affected ranges and regenerates downstream steps when a user changes earlier logic \citep{sabouri2026pista}. For agent memory, \citet{yao2026forgetting} restore the state before a specified input and regenerate the subsequent trajectory without that input. Our recovery test checks whether alternative operations for the remaining requests change the final workbook.

\section{Discussion}
A spreadsheet formula records which cells a value depends on. A saved query also records a dependency, but it leaves open whether a report should keep tracking its source. If the user approved a particular value for a closing record, rerunning the correct query can still give the wrong repair. The same distinction arises when a configuration value is derived from another setting.

A recovery interface could show the cells on which the possible repairs differ. The room manager would see a choice between 110 and 130 seats. In the auditor example, every replay ends with the same contact. Where outcomes do differ, the relevant question is whether the user delegated the choice. Either bicycle repair could take the express slot, while choosing which headcount to copy required consultation.

\section{Scope and Limitations}
Agreement covers the outcomes represented in the journal. Original writes and additional examples can reject candidates, but they cannot establish that the candidate language covers every authorized outcome. Our multi-edit studies use deterministic operations, fixed external inputs, synthetic histories and simulated replies. We tested new workflows generated in separate LLM sessions without access to the operation grammar. Concurrent actions and irreversible external effects require further execution and authorization semantics. The further question of which ambiguities a user considers worth resolving calls for a study with human collaborators.

The native spreadsheet evaluation measures single-edit transfer on public files and scores only annotated target values. The coding agent saw both demonstrations during synthesis and the third input afterward. A field study of collaborative edits, later withdrawals and accepted repairs could measure the human cost of sign-off and how often the available record suffices once contributors are unavailable.

\section{Conclusion}
A correct write records what happened once. Selective undo asks how later requests should behave when an earlier decision changes. In our experiments, recording a formula preserved a dependency hidden by the displayed value. Replaying the later requests revealed when different operations led to the same repair. An agent that maintains shared work should let a collaborator withdraw one decision and reopen only the choices that can still change the outcome.

\section*{AI Use Statement}
We used generative AI tools to copyedit an early draft of the paper and GitHub Copilot for minor code completions and edits. We reviewed the AI-assisted code, verified the paper’s claims and results, and take full responsibility for its contents.

\bibliography{references}
\appendix
\setcounter{secnumdepth}{2}
\counterwithin{table}{section}
\counterwithin{figure}{section}
\section{Multi-Edit Evaluation}
\label{app:replay}

\subsection{Histories and Sign-Off Evidence}
\paragraph{Histories and withdrawals.}
A language model generated the development histories. Each history starts with an ordered sheet of named rows, columns and typed cell values. The 20 development families each supply two numerical instances and two request wordings per instance. The paired wordings produce identical original writes. Withdrawing the designated edit (the first, second or third in its history) leaves at least two subsequent edits. In 36 of the 40 pairs the two wordings then give different reference outcomes. Of the 80 designated withdrawals, 62 have a unique defined target, 12 admit multiple outcomes and six become undefined. The original 18-option verifier was fixed before scoring this cohort. Its four incorrect commitments motivated the wider candidate set.

We fixed the wider verifier before evaluating 16 new families of two histories each. A separate Codex session generated these histories. It had access to the operation executor and the file format for specifying a history. Earlier examples, evaluation and policy code, model decisions, and results were withheld. Of the 32 designated withdrawals, 26 have uniquely defined targets, two have ambiguous targets and four have undefined targets. On the latter six, any automatic commitment is wrong. The same histories also admit other withdrawals with at least two surviving edits, giving 128 additional decisions in development and 34 in the held-out cohort. Comparisons use the same withdrawals within each cohort. Confidence intervals resample whole families.

\begin{table*}[t]
\centering
\setlength{\tabcolsep}{4.0pt}
\begin{tabular}{@{}llrrrrrrrr@{}}
\toprule
& & \multicolumn{4}{c}{Development (80 withdrawals)} & \multicolumn{4}{c}{Held out (32 withdrawals)} \\
\cmidrule(lr){3-6}\cmidrule(l){7-10}
Verification candidates & Model command & Exact & Wrong & Held & Reach / 62 & Exact & Wrong & Held & Reach / 26 \\
\midrule
Initial menu (up to 18) & Omitted & 43 & 4 & 33 & 54 & 19 & 1 & 12 & 25 \\
Lift 18-candidate limit & Omitted & 42 & 3 & 35 & 56 & 19 & 1 & 12 & 25 \\
Add request candidates & Omitted & 41 & 0 & 39 & 61 & 19 & 0 & 13 & 26 \\
\midrule
Initial menu (up to 18) & Checked & 43 & 3 & 34 & 57 & 19 & 1 & 12 & 25 \\
Lift 18-candidate limit & Checked & 42 & 3 & 35 & 59 & 19 & 1 & 12 & 25 \\
Add request candidates & Checked & 41 & 0 & 39 & 62 & 19 & 0 & 13 & 26 \\
\bottomrule
\end{tabular}
\caption{Candidate coverage with sign-off evidence fixed. Candidate sets expand down each block. Reach counts uniquely defined targets produced by at least one candidate sequence. Held counts deferrals.}
\label{tab:retained-operations}
\end{table*}

\paragraph{Workbook semantics.}
The executor can insert a named row, assign or copy a cell value, add or multiply by a constant, or impose a floor or ceiling. An update can target named rows, all rows satisfying a numerical threshold, or the unique row attaining a column maximum. A missing required cell or a tied maximum makes the corresponding operation undefined. Final equality compares row identities and order, column names and every cell value. An integer and a floating-point value compare equal when their numerical values match. Booleans remain distinct from numbers. During replay we preserve distinct intermediate numeric representations because later operations can distinguish them.

\paragraph{Sign-off and candidate construction.}
At sign-off the question policy takes up to 18 candidates that fit the observed write. It selects a hypothetical input before the reply is computed. We execute the history's reference interpretations on that input to simulate the reply. If all yield the same workbook, the reply gives that workbook. If all are undefined, the reply reports undefined execution. If the interpretations disagree, the reply leaves the choice unspecified and all candidates remain. On three development edits, the definite reply fell outside the question menu's predictions. Storing the input and reply lets us check candidates proposed later. Replay merges identical intermediate states. No designated withdrawal reached the limit of 2,048 states.

\paragraph{Reachability and agreement.}
On the 32 held-out histories, the narrowest menu omitted one of the 26 uniquely defined targets. Removing the 18-candidate limit still missed it. Including candidates generated from the request reached all 26 (Table~\ref{tab:retained-operations}). The seven uniquely defined cases that the full verifier deferred each had a competing reachable outcome. Of 34 secondary withdrawals on these same histories, the original menu yielded 18 exact and two wrong repairs. The full verifier retained the 18 exact repairs and deferred on the remaining 16.

\subsection{Constraints from Language and Follow-up Questions}
\label{app:request-constraints}

The checks use the original request, the workbook and the model's command. A deterministic parser proposes operations that must reproduce the original write and fit the sign-off evidence. If the checked model command matches one surviving parse, the first check retains all surviving parses. A second check uses lexical cues to constrain fields such as the target, source, operation or value. A matching number alone cannot distinguish an assignment, an increment and a bound. A detected disjunction or an unspecified reply disables both restrictions. Both require a model command that survives execution checks. In the absence of a restriction, all compatible candidates remain. The checks were developed on the 80 histories and frozen before rescoring the 32. Aggregate results and worked examples from the earlier analysis of those 32 were already known.

\begin{table}[ht]
\centering
\setlength{\tabcolsep}{3pt}
\begin{tabular}{@{}lrrr@{}}
\toprule
Restriction & Dev.\ 80 & Test 32 & Earlier 96 \\
\midrule
All consistent operations & 41/0 & 19/0 & 70/0 \\
Compatible command & 51/4 & 22/0 & 79/6 \\
Compatible parses & 43/2 & 21/0 & 84/0 \\
Corroborated parses & 42/0 & 20/0 & 76/0 \\
Corroborated fields & 45/0 & 20/0 & 74/0 \\
Both checks & 45/0 & 21/0 & 76/0 \\
\bottomrule
\end{tabular}
\caption{Exact / wrong repairs under final agreement with the same candidate pool and replies before applying each restriction. The earlier cohort contributes two withdrawals per history.}
\label{tab:request-constraints}
\end{table}

Restricting to the model command alone recovered one more held-out workbook than the combined checks. It also committed four wrong workbooks on development and six in the earlier cohort (Table~\ref{tab:request-constraints}). Using the parser alone returned eight more exact workbooks than the combined checks on the earlier cohort and made two wrong commitments on development. In the earlier cohort the model chose its command from the sign-off menu. Applying both checks to the original 18-option menu gave 76 exact and four wrong repairs on its 96 withdrawals. With the wider candidate set, both checks preserved every prior commitment. All six additional exact repairs came from the designated withdrawals, raising their count from 22 to 28 of 48. Both methods resolved all 48 alternate withdrawals.

\paragraph{Follow-up protocol.}
For each surviving edit, we generate hypothetical workbooks other than the observed inputs, previous question inputs, and inputs the verifier can reach at that edit after withdrawal. For every candidate answer, we filter the operations and replay the suffix. We prefer the question maximizing the fraction of candidate operations whose answer would settle the final workbook. Ties favor fewer distinct remaining outcomes, averaged over candidates. We ask only if some possible answer could resolve a disagreement. We compute the simulated reply after fixing the question. An unspecified reply preserves the original decision. In a post-selection check on designated withdrawals, no question input or definite reply equaled the final reference workbook in either cohort.

With both request checks in place, 25 follow-up questions raised exact repairs from 45 to 58 on the 80 development withdrawals. On the 32 designated held-out withdrawals, the policy asked three questions and recovered 23 workbooks in total. Using those same three opportunities, a question selected for disagreement about the individual edit recovered 22. Uniformly choosing the question gave 22.33 in expectation. On the 34 additional withdrawals, four questions raised the count from 22 to 26, compared with 24 for individual-edit disagreement and 23.67 for uniform choice. No policy produced a wrong repair. All gains here include the additional recovery-time interaction.

\subsection{Candidate Coverage and Replay Controls}
\paragraph{Omitting operation types at recovery.}
To isolate missing operations, we removed one candidate type at a time from every surviving edit. We tested seven types that can change the workbook, plus identity. Every comparison uses the same original writes, question inputs and replies. Each of 80 development and 32 held-out withdrawals was scored once per omission. Restoring all types reproduced the full verifier's decision on every withdrawal.

\begin{table}[ht]
\centering
\setlength{\tabcolsep}{3pt}
\begin{tabular}{@{}lrrrrrr@{}}
\toprule
& \multicolumn{2}{c}{Dev.} & \multicolumn{4}{c}{Held out} \\
\cmidrule(lr){2-3}\cmidrule(l){4-7}
Type omitted & Exact & Wrong & Exact & Wrong & Write & Reply \\
\midrule
None & 41 & 0 & 19 & 0 & 0 & 0 \\
\midrule
Add & 33 & 0 & 10 & 0 & 2 & 13 \\
Cap & 39 & 2 & 18 & 0 & 0 & 1 \\
Copy & 13 & 8 & 14 & 2 & 0 & 8 \\
Floor & 37 & 2 & 20 & 1 & 0 & 0 \\
Identity & 41 & 0 & 19 & 0 & 0 & 0 \\
Insert & 41 & 0 & 14 & 0 & 10 & 0 \\
Multiply & 40 & 0 & 18 & 0 & 2 & 1 \\
Set & 18 & 2 & 6 & 0 & 20 & 2 \\
\bottomrule
\end{tabular}
\caption{Omitting one operation type on 80 development and 32 test withdrawals. Write and Reply count test cases that lose all candidates for an edit when checking its original write or a subsequent reply, respectively.}
\label{tab:omit-type}
\end{table}

Of the 256 held-out history--omission pairs, 34 had no surviving explanation for at least one original write. In another 25, every write had an explanation but a sign-off reply ruled out every explanation for one edit. The full verifier deferred on three histories that a reduced set repaired incorrectly, two after removing copy and one after removing the floor operation (Table~\ref{tab:omit-type}). The omission frequencies are fixed by design.

\paragraph{Literal, single-operation and voting controls.}
Table~\ref{tab:prospective} uses the original question menu. Literal replay applies each surviving edit's observed writes. The single-operation control saves the highest-ranked compatible operation from the request-based compiler, using a fixed candidate order for missing rankings or ties. Plurality gives each retained operation equal weight at its edit, retains the weight of undefined paths, and commits only if one defined workbook is the unique mode. At a common coverage of 47 attempts, literal replay, the saved operation and final agreement made 30, nine and four errors, respectively. Confidence ranks and an outcome-independent tie break determined the 47 attempts for each rule. For Table~\ref{tab:finalagreement}, we instead compare all commitments made by each agreement rule without matching coverage. Its paired interval for the gain resamples 16 held-out families with replacement and uses the 2.5th and 97.5th percentiles of the exact discrete bootstrap distribution.

\begin{table}[ht]
\centering
\begin{tabular}{@{}lrrr@{}}
\toprule
Recovery rule & Exact & Wrong & Held \\
\midrule
Replay literal writes & 26 & 46 & 8 \\
Save one compatible operation & 49 & 22 & 9 \\
Most frequent final workbook & 44 & 16 & 20 \\
Require one operation per edit & 15 & 0 & 65 \\
Require one workbook per step & 39 & 4 & 37 \\
Require one final workbook & 43 & 4 & 33 \\
\bottomrule
\end{tabular}
\caption{Recovery on 80 development withdrawals from confirmed writes. The operation-based rules use the original menus (up to 18 candidates) and the same 251 sign-off replies, including unspecified answers.}
\label{tab:prospective}
\end{table}

\paragraph{Costs of asking and replaying.}
The sign-off policy asked 251 questions during development and 62 on the held-out histories. Asking at every eligible opportunity after the first edit took 272 and 68 questions, respectively, and recovered one additional designated workbook per cohort. Including the first edit increased the counts to 328 and 90 questions with the same outcomes. With the original 18-option verifier and at most one question per development history, choosing when an answer could matter to a withdrawal gave six exact repairs. Asking at the first eligible later edit yielded four. Both policies deferred on every remaining history.

\paragraph{Why several replies can matter.}
Two meter histories illustrate how an answer about one edit can change the value of asking about another (Table~\ref{tab:meter-answers}). Both revise a meter reading from 12 to 16, copy the reading to the bill, write 13 to the bill and add a standing charge of two. The observed final bill is 15. Withdrawing the first edit restores the reading to 12. A cap of 13 leaves that amount unchanged, giving a final bill of $12+2=14$. An assignment of 13 gives $13+2=15$. For the cap, omitting any one reply leaves at least three possible outcomes. For the assignment, the later fixed amount supersedes the earlier copy. Replies about the assignment and the standing charge suffice. Across all 13 designated withdrawals newly resolved by sign-off, nine needed one of the recorded replies, three needed two and one needed three.

\begin{table}[t]
\centering
\begin{tabular}{@{}lrr@{}}
\toprule
Sign-off replies retained & Cap at 13 & Enter 13 \\
\midrule
None & 17 & 17 \\
All except the starting bill & 3 & 1 \\
All except the cap or fixed amount & 4 & 4 \\
All except the standing charge & 3 & 2 \\
All three & 1 & 1 \\
\bottomrule
\end{tabular}
\caption{Number of possible outcomes after withdrawing the same meter revision. Counts include undefined outcomes. With all three replies, the final bill is 14 under the cap and 15 under fixed entry.}
\label{tab:meter-answers}
\end{table}

\paragraph{A matched question budget.}
For a matched-cost control, we allocated 62 questions uniformly among the 68 eligible opportunities after the first edit, keeping each opportunity's hypothetical input and simulated answer fixed. If a history contains $m$ opportunities, a particular subset of $k$ has probability $\binom{68-m}{62-k}/\binom{68}{62}$. Enumerating its subsets gives the exact expected number of repairs. On the 32 designated withdrawals the uniform allocation gave 18.21 expected exact repairs and the online policy gave 19. On the 34 additional withdrawals the counts were 18.89 and 18. Across all 66 decisions the two allocations therefore yield about 37 exact repairs each. Neither produced a wrong repair. Asking all 68 questions recovered 20 designated and 20 additional withdrawals.

\paragraph{Cost of reconstruction.}
A transcript can reconstruct the checked menus from its observed writes and worked examples. On all 208 development withdrawals, reconstructing the original menus reproduced the stored decisions. Caching them in either representation avoided 216 calls to reconstruct a menu across the 80 designated withdrawals. In three interleaved single-threaded runs on an Intel Xeon Platinum 8573C, median recovery per designated withdrawal took 9.96\,ms when reconstructing the menus, 0.073\,ms with stored menus and 0.070\,ms with cached transcript menus. Sign-off took 25.6\,ms per history, excluding response time. Storing the menus added a median of 1,363 uncompressed bytes per history.

\paragraph{Forward execution and verification.}
Both interfaces used the March 17, 2026 snapshot of GPT-5.4 mini, with temperature zero and reasoning disabled. Each model call received the visible pre-edit sheet and the current request. The finite-choice interface offered suggested commands and clarification, with a 192-token output limit. Its options could express every original write on at most 34 of the 80 development histories. The direct interface allowed any command in the grammar or a request for clarification, with a 320-token JSON output limit. We replayed the issued commands on their own evolving workbooks and verified the model-visible prompt at each step until the first failure. On the 32 held-out histories, the direct-command interface reproduced every write in 24 and the finite-choice interface in none. We checked file digests, reconstructed the prompts, rescored the recorded responses and reproduced the question and candidate ablations. The paired family interval and question-budget controls were recomputed from the per-withdrawal decisions.

\paragraph{Earlier matched-evidence controls.}
An earlier study used 12 development histories in three families and 48 test histories in 12 disjoint families. Each test family supplied two numerical instances and two wordings per instance. We evaluated two withdrawals per history. Withdrawing the second edit distinguished 22 of the 24 pairs. Withdrawing the first yielded the same target within each pair. Of 96 test withdrawals, 86 had a unique defined target, four were ambiguous and six were undefined. The sign-off simulation yielded 184 defined answers and six unspecified replies. No diagnostic input matched the revised input for its corresponding edit. The model could choose a compatible operation at sign-off or revisit the request at recovery using the same sign-off evidence.

\begin{table}[ht]
\centering
\begin{tabular}{@{}lrrrr@{}}
\toprule
& \multicolumn{2}{c}{Writes only} & \multicolumn{2}{c}{With sign-off} \\
\cmidrule(lr){2-3}\cmidrule(l){4-5}
Model and record & Exact & Wrong & Exact & Wrong \\
\midrule
Qwen2.5 1.5B & & & & \\
\quad Saved operation & 0 & 0 & 14 & 0 \\
\quad Transcript & 0 & 0 & 14 & 0 \\
GPT-5.4 mini & & & & \\
\quad Saved operation & 78 & 12 & 79 & 10 \\
\quad Transcript & 77 & 11 & 79 & 11 \\
\bottomrule
\end{tabular}
\caption{Recovery from confirmed writes on two withdrawals per history (48 histories). Cases outside the exact and wrong columns were deferred.}
\label{tab:multi-edit}
\end{table}

At 72 attempts, the saved GPT operation made six wrong repairs and transcript reinterpretation made seven (paired difference $-1.0$ per 100 withdrawals, 95\% family-bootstrap interval $[-3.1,0.0]$). The two policies differed in when they used the model. Saving the operations took 76 model decisions at sign-off and none at recovery. Reinterpreting the transcript took 118 decisions at recovery. With sign-off evidence and no threshold, both Qwen2.5 1.5B policies made 14 exact repairs and deferred 82 times (Table~\ref{tab:multi-edit}).

\paragraph{Calibrating abstention.}
We scored the earlier model predictions retrospectively, using their original menus and replies. For inverse menu size we took the smallest inverse size over surviving edits. The next-state score multiplies, along the chosen path, the fractions of compatible candidates yielding each predicted next workbook. For final-output support we assigned each retained operation equal weight at its edit, propagated all sequences and summed the weight reaching the proposed workbook. Undefined paths retain their weight. The resulting score measures candidate agreement. A policy that declined to make a prediction has no output to score.

For each score we chose the lowest observed threshold maximizing development coverage with zero observed errors. All 24 development withdrawals had uniquely defined targets. Both GPT policies predicted all 24 correctly. The thresholds were one-quarter for inverse size and two-thirds for each support score. Allowing up to 5\% or 10\% empirical error on development gave the same cutoffs. The transferred thresholds admit all tied scores together. Figure~\ref{fig:recovery-coverage} plots errors among attempted repairs against attempts as a fraction of all 96 held-out withdrawals. Within a score tie the curve averages over random orderings. A separate rule proposed the modal workbook itself. It required a unique defined mode and, when paths diverged, no unresolved sign-off reply. Its two-thirds cutoff admitted 71 exact repairs and two wrong.

The single-operation rows of Table~\ref{tab:matched-menu} are retrospectively matched to 70 attempts using inverse menu size. For each policy every prediction tied at the cutoff was exact. Their six and seven errors occurred in two and three of the 12 test families, respectively. At 70 attempts, next-state support gave zero or one error for saved operations and one or two for reinterpretation, depending on the order within ties. Requiring agreement after each step resolved 68 withdrawals without error. On the 48 designated withdrawals, intermediate and final agreement resolved 20 and 22, respectively. Both resolved all 48 alternate withdrawals.

\begin{table}[ht]
\centering
\begin{tabular}{@{}lrrr@{}}
\toprule
Recovery rule & Exact & Wrong & Deferred \\
\midrule
One operation at sign-off & 64 & 6 & 26 \\
One operation at recovery & 63 & 7 & 26 \\
Agreement after each edit & 68 & 0 & 28 \\
Final agreement & 70 & 0 & 26 \\
\bottomrule
\end{tabular}
\caption{Repairs on 96 withdrawals. The single-operation policies were ranked by inverse menu size and retrospectively matched to 70 attempts. The agreement rules use their own acceptance criteria.}
\label{tab:matched-menu}
\end{table}

\paragraph{Comparing policies at 76 attempts.}
We held the single-operation predictions fixed and recomputed their final-output support in three candidate sets. The predicted sequences remained admissible for all 89 saved and 90 reinterpreted predictions throughout. At 76 attempts, a coverage level chosen retrospectively, uniform tie breaking on the original menus gave 2.82 expected errors for saved operations and 3.25 for reinterpretation (ranges 1--5 and 2--5). The wider menus gave 1.33 and 1.57 (ranges 1--2 and 1--3). After applying the request constraints, 76 predictions under each policy attained full support. All were exact, matching constrained final agreement.

On these 96 withdrawals, final agreement yielded 24 exact workbooks from writes alone and 70 with sign-off replies, with no wrong commitments. Asking only when a reply could affect a possible repair cut the question count from 190 to 158 with identical decisions. A separate executor check used 9,984 histories built from repeated templates and supplied the actual original commands. It yielded 9,600 exact repairs and 384 required deferrals.

\subsection{Generating Histories Without Access to the Operation Grammar}
\label{app:fresh-programs}
In a separate session, a language model generated two single-sheet histories in each of eight domains, including event registration, maintenance and library operations. It supplied the initial workbooks, requests, designated withdrawals and executable reference interpretations without access to the verifier or grammar. All 16 histories and 57 edits entered evaluation. Fourteen withdrawals had a unique defined outcome, one permitted two distinct outcomes and one became undefined. Every policy received the same nine simulated sign-off replies collected by the original typed journal.

To propose commands or programs, each model session received a shuffled batch of requests, initial row and column names, and field types. Shared schemas could reveal which requests belonged together. The sessions had no access to cell values, original outputs, reference programs, withdrawals or scoring feedback. When restricted to the operation grammar, the model proposed commands for 28 of 57 edits. Two separate sessions of the same model proposed general-purpose programs. The typed verifier's coverage gap motivated this exploratory comparison. We fixed the program files and comparison protocol before scoring their outputs.

\begin{table}[ht]
\centering
\begin{tabular}{@{}lrrr@{}}
\toprule
Candidate source & Exact & Wrong & Held \\
\midrule
Typed verifier & 1 & 8 & 7 \\
Checked program A & 14 & 0 & 2 \\
Checked program B & 14 & 1 & 1 \\
Both programs only (post hoc) & 14 & 0 & 2 \\
Typed and both programs & 4 & 0 & 12 \\
\quad With corroboration & 11 & 0 & 5 \\
\bottomrule
\end{tabular}
\caption{Repairs on 16 histories generated without access to the operation grammar. Fourteen have uniquely defined targets. All policies use the same observed writes and replies.}
\label{tab:fresh-programs}
\end{table}

Every generated program reproduced its original write and all definite replies for that edit. The union of candidates keeps both programs and every compatible typed operation. A further check compares the two programs on variations of the original sheet (Table~\ref{tab:fresh-programs}). When they agreed on every variation, at least one distinct variation had a defined result, and the reply left no explicit choice open, we kept the programs and the typed operations that matched their predictions. Otherwise we retained the full union. The check narrowed 30 of 57 menus. Its variations changed numbers and text while preserving row order, membership and Booleans. Agreement on these probes is a heuristic.

In the grant history, withdrawing a corrected score separated the highest-scoring project from the first-ranked one. Program~A withheld the edit and program~B selected by rank. All multi-candidate policies deferred. In a post hoc comparison we dropped the typed candidates and replayed all combinations of the two checked programs. This reproduced the 14 exact repairs and two deferrals of program~A. In a registration history, the probes preserved the attendance flag. A fixed list of names and a rule selecting checked-in guests therefore still fit the evidence. Replaying them exposed a difference on the revised workbook.

\subsection{Prospective Evaluation on Two New Workbook Collections}
\label{app:blind17}
For prospective evaluation, we used two new LLM sessions to generate histories. Each session produced two histories for each of eight workflows, supplying the initial sheets, instructions, executable reference interpretations and designated withdrawals. Neither session had access to the executor, candidate programs or verifier. To generate candidate programs, two separate sessions of the same model received the same shuffled batch of 110 requests with the initial row and column names and scalar types. Shared schemas could reveal relationships between requests. Neither session saw cell values, observed outputs, withdrawal positions or reference programs. Each supplied a preferred program and up to three plausible alternatives per request. We froze the programs and replay policies before scoring the 32 withdrawals.

At sign-off we retained programs reproducing the confirmed whole-workbook edit. For each possible earlier withdrawal the journal propagated the possible workbooks through the current prefix. The question policy scored a hypothetical input by the program pairs it separated. For each pair and each earlier withdrawal, it computed the fraction of distinct reachable, defined workbooks on which the two programs differed. Summing these fractions across withdrawals gave the pair its weight. We excluded the original workbook and all represented inputs after a withdrawal. A matched control used the same question opportunities and instead separated the most program pairs. Each policy asked seven questions. None used an actual revised input. All seven replies were unspecified, so the resulting repairs were identical to those obtained from the original writes alone.

The single-program baseline interleaved the two sessions' ranked lists and selected the first fully executable sequence after withdrawal. Reversing the order of the two lists in ties gave the same counts. For calibration, we gave equal weight to each session with surviving programs at an edit, then divided its weight equally among those programs. A workbook's support sums the resulting sequence weights. On the 16 earlier histories, where each session supplied one program per edit, the threshold admitting the most predictions with zero observed errors was full support. On the new histories it admitted exactly the same 18 repairs as final agreement. Intermediate agreement also gave the same decisions. Of 19 uniquely defined targets, one was unreachable because both sessions generated programs that wrote \emph{Friday} where the recorded format was \emph{Fri}. Six other withdrawals made a required operation undefined.

\begin{table}[ht]
\centering
\setlength{\tabcolsep}{3pt}
\begin{tabular}{@{}lrrrr@{}}
\toprule
Recovery policy & Unique & Deleg. & Ask & Held \\
\midrule
First executable sequence & 18 & 3 & 4 & 7 \\
Most frequent workbook & 18 & 1 & 1 & 12 \\
\quad Support $\geq 2/3$ & 18 & 1 & 0 & 13 \\
Single, calibrated & 18 & 0 & 0 & 14 \\
Final agreement & 18 & 0 & 0 & 14 \\
\bottomrule
\end{tabular}
\caption{Commitments and deferrals on 32 withdrawals using confirmed writes alone. Unique counts exact repairs to unique targets. Deleg. and Ask count commitments labeled as delegated choices or as requiring clarification, respectively. Held includes six undefined cases.}
\label{tab:blind17}
\end{table}

The two sessions that generated the histories later labeled what each withdrawal permitted, without seeing the evaluated systems or their decisions. The labels allowed either warmup room, either class for an extra planting flat, and either of two equally fast repairs for the express bicycle slot. They required clarification about which headcount to copy, which rye batch to use, which neighboring room to match, and how to round a midpoint runtime. Each of the seven commitments on divergent outcomes under unrestricted replay matched a reference interpretation (Table~\ref{tab:blind17}). A policy that deferred on an unspecified reply unless the final workbooks agreed also returned the 18 unique repairs without an unauthorized commitment, using seven simulated replies. The two-thirds support threshold was fixed before the permission judgments and additionally accepted the delegated bicycle choice.
\section{Native Spreadsheet Evaluation}
\label{app:workbooks}

\paragraph{Instruction selection.}
We developed the rules on the 200-instruction SpreadsheetBench public sample. From the release of 912 instructions we excluded those 200 IDs, two further instructions with matching wording and one duplicate, leaving 709. We inspected the annotated target range in both the input and answer for the source workbook and each alternative. A recorded Excel error or missing formula cache excluded 167 instructions. File, worksheet or range problems excluded 19 more. Of the remaining 523 instructions, 63 showed no change in normalized target values in at least one input--answer pair. Each of the 460 eligible instructions (Table~\ref{tab:eligible-ids}) contributed two transfers. Variants 1 and 2 serve as demonstrations for variant 3, then variants 2 and 3 exchange roles. Each direction receives only its demonstrations, the revised input, and the task metadata. The completed test workbook determines eligibility and scores. Requiring an observable change somewhere in each example admits individual cells whose contents change while their values stay fixed. This evaluation scores normalized values at every annotated address, treating blanks as empty, converting dates to day numbers, and rounding numbers to two decimal places. Formula identity, formatting, and changes outside the target are unscored. A policy returns no output if all its candidate and fallback executions defer or fail.

\begin{table*}[t]
\centering
\small
\begin{tabular}{@{}p{0.13\textwidth}p{0.83\textwidth}@{}}
\toprule
ID group & Eligible instruction IDs \\
\midrule
\multicolumn{2}{@{}l}{\emph{Cell-level IDs (292 instructions)}} \\
0--9,999 & 1530, 1563, 1925, 2015, 2212, 3002, 3048, 3413, 3911, 4225, 4562, 5192, 5835, 6239, 6698, 7665, 7902, 9391, 9448, 9569 \\
10,000--19,999 & 10281, 10452, 10493, 10660, 11276, 11842, 12307, 12864, 14625, 15387, 15671, 15827, 15829, 16511, 17047, 17111, 17251, 18137, 18935, 19032 \\
30,000--39,999 & 31011, 31202, 31745, 31746, 32293, 32337, 32764, 32895, 32975, 33094, 33157, 33355, 33471, 33722, 33791, 34033, 34210, 34365, 34469, 34493, 35387, 35742, 36097, 36191, 36277, 36281, 36745, 36764, 36842, 37062, 37086, 37228, 37609, 37615, 37900, 37962, 38074, 38462, 38662, 38823, 38969, 38985, 39046, 39180, 39432, 39515, 39604 \\
40,000--49,999 & 40478, 40536, 40758, 40943, 41265, 41297, 41589, 41680, 41692, 41857, 41969, 42058, 42110, 42216, 42217, 42378, 42515, 42526, 42897, 42902, 43227, 43436, 43589, 43657, 43695, 43939, 44278, 44287, 44296, 44344, 44628, 45025, 45194, 45300, 45372, 45635, 45937, 46121, 46240, 46646, 46897, 47353, 47699, 47741, 47798, 47827, 47842, 48034, 48257, 48527, 48588, 48643, 48715, 48799, 48921, 48924, 48930, 48950, 48969, 48975, 48982, 48983, 49036, 49118, 49196, 49467, 49613, 49665, 49782, 49834, 49857, 49939 \\
50,000--59,999 & 50088, 50232, 50233, 50250, 50322, 50324, 50442, 50472, 50486, 50521, 50526, 50534, 50573, 50577, 50630, 50641, 50681, 50682, 50683, 50755, 50796, 50811, 50916, 50952, 50971, 51030, 51090, 51249, 51262, 51359, 51431, 51586, 51741, 51807, 51859, 51913, 52021, 52450, 52541, 52807, 52841, 52888, 52917, 52931, 53117, 53167, 53174, 53305, 53383, 53533, 53636, 53957, 53965, 54057, 54144, 54201, 54205, 54238, 54274, 54474, 54675, 54717, 54781, 55039, 55085, 55126, 55135, 55260, 55421, 55515, 55609, 55667, 55794, 55817, 55834, 55883, 55965, 55976, 55977, 55979, 56274, 56378, 56451, 56475, 56561, 56597, 56599, 56920, 56921, 56975, 56995, 56996, 57029, 57090, 57105, 57117, 57137, 57225, 57427, 57445, 57448, 57558, 57662, 57693, 57728, 57771, 57928, 57989, 58047, 58109, 58147, 58221, 58499, 58523, 58656, 58669, 58701, 58723, 58781, 58829, 58890, 58904, 59160, 59185, 59279, 59340, 59595, 59743, 59787, 59791, 59794, 59932, 59979 \\
\midrule
\multicolumn{2}{@{}l}{\emph{Sheet-level IDs (168 instructions)}} \\
$<100$ & 17-35, 19-16, 22-12, 22-47, 23-24, 24-23, 30-27, 37-23, 40-43, 56-46, 59-21, 61-4, 62-48, 66-24, 69-17, 76-43, 79-7, 82-30, 82-38, 84-38, 91-34, 94-8, 94-28, 97-36, 98-21, 99-3 \\
100--199 & 105-24, 108-24, 109-21, 118-10, 118-50, 120-24, 122-5, 122-39, 124-46, 132-4, 134-14, 141-20, 142-12, 142-19, 145-13, 146-49, 147-48, 156-8, 156-14, 157-4, 157-37, 159-7, 164-22, 166-27, 170-13, 172-10, 175-10, 184-6, 184-45, 185-13, 188-45, 188-46, 188-47, 192-22, 194-19, 196-35 \\
200--299 & 200-27, 203-16, 204-39, 209-30, 211-13, 212-7, 212-20, 212-45, 225-4, 225-40, 227-40, 228-19, 230-16, 236-22, 247-14, 247-24, 253-22, 254-34, 260-16, 267-18, 267-21, 279-23, 280-17, 289-3, 290-1, 290-27, 297-42 \\
300--399 & 300-19, 302-1, 304-35, 307-46, 312-46, 315-23, 319-11, 321-9, 325-44, 330-23, 333-29, 334-11, 336-1, 340-2, 341-14, 341-40, 342-46, 343-20, 353-6, 353-19, 353-29, 359-21, 367-23, 368-44, 374-18, 383-16, 384-4, 388-47, 398-47, 399-14 \\
400--499 & 408-39, 414-20, 415-45, 416-15, 416-27, 418-25, 427-35, 430-39, 433-47, 435-36, 438-24, 450-9, 453-49, 455-35, 456-19, 458-49, 462-45, 463-17, 470-22, 477-45, 486-17, 490-49, 491-6, 496-34, 499-10 \\
500--599 & 516-46, 520-31, 530-28, 531-18, 531-48, 532-24, 534-26, 535-20, 547-18, 547-43, 560-16, 567-21, 575-16, 577-40, 585-41, 587-38, 592-34, 596-20, 596-28, 598-14, 598-46, 599-9 \\
CF & CF\_5348, CF\_28312 \\
\bottomrule
\end{tabular}
\caption{Eligible SpreadsheetBench instructions, each tested in two transfer directions. Hyphenated sheet-level IDs are grouped by their numeric prefix.}
\label{tab:eligible-ids}
\end{table*}

\begin{figure}[ht]
\centering
\includegraphics[width=\columnwidth]{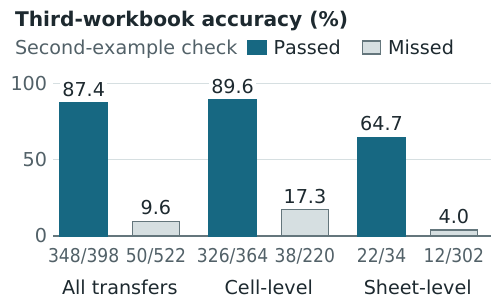}
\caption{A pass means the one-example record reproduced the target values on the second workbook. Fractions give exact third-workbook outputs out of all transfers in each group.}
\label{fig:validation}
\end{figure}

\paragraph{Native and inferred rules.}
The original one-example policy first tries the native writes at addresses whose normalized values changed. If they fail to reproduce the demonstrated targets, it tries the observed literals. Across 603 eligible source--alternative pairs from 310 instructions with a formula at a changed target address in the source example, native writes reproduced both examples on 354 pairs. Using the literal record as a fallback when the native record failed on the source recovered 375 pairs, compared with 99 for literal replay alone (gain of 45.8 percentage points, $95\%$ instruction-bootstrap interval $[40.8,50.8]$). This pairwise diagnostic has its own eligibility rule and denominator. In the earlier two-example policy, the most recent native script that fits both demonstrations has priority. The local-rule fallback tests constants, neighboring cells, offsets, scales and affixes. The structured fallback tests a shared relation across a column or an operation on whole rows and verifies the recalculated workbook. The original one-example record was exact on the third workbook in 87.4\% of transfers that passed the second-example check and 9.6\% of those that missed it (Figure~\ref{fig:validation}). The gap was 77.9 percentage points overall (95\% interval $[71.7,83.3]$), 72.3 for cell-level transfers ($[64.0,80.2]$), and 60.7 for sheet-level transfers ($[37.8,79.3]$). The interval for the 603 pairs uses 10,000 bootstrap resamples. The three intervals for the second-example check use 5,000. Each resample keeps observations from the same instruction together. The check defines the groups, so these gaps measure predictive association.

\paragraph{Workbook lookup and controls.}
For each changed target, the lookup matches its pair of demonstrated values against pairs at source cells. It prefers address relations shared down a column when available. Otherwise it considers the matching source cells individually, or retains the demonstrated value when both examples agree. Sources must predict the same value on the new input, and any available lookup and row-rule patches must agree on their edits. Both policies start with the native and local rules. One proceeds directly to lookup. The other preserves any structured output and tries lookup only on the remaining transfers.

On the 284 public transfers (142 instructions) and 920 held-out transfers, the policy took the first available output in its specified order before revealing its score. The public structured, lookup and combined policies returned 130, 132 and 137 exact outputs, with 12, 26 and 24 errors, respectively. On the held-out set the combined policy added exact outputs on 23 distinct instructions beyond the structured rules. Compared with the one-workbook record it gained 41 exact transfers on sheet-level tasks (46 errors corrected, five exact withheld) and lost 12 on cell-level tasks (12 corrected, 24 withheld). The net gain of 29 exact transfers over the original one-example record had a $95\%$ paired interval of $[7,51]$. This comparison used 3,000 bootstrap samples of 460 whole instructions, keeping both directions together.

We also used public data to choose a more selective fallback. We enabled lookup for a task type if it added more exact than wrong outputs on public structured deferrals. Cell-level tasks passed (two exact, one wrong) and sheet-level tasks did not (five exact, 11 wrong). This gave 408 exact, 76 wrong and 436 withheld on held-out transfers. A second control tried the latest demonstration's own validated script on remaining deferrals, using the same public criterion within task type and presence of a formula write in either demonstration. Only cell-level tasks with a formula write passed. This gave 411 exact, 89 wrong and 420 withheld. These policies returned 132 and 134 exact outputs, with 13 and 14 wrong, on the public transfers used to select the gates.

\paragraph{Recording formulas and replaying shared operations.}
The revised native recorder extracts the writes at fixed addresses by comparing Excel cell types and contents within the annotated range. It stores literals, formulas, and the extent of an array formula. The display-based control changes only the address-selection criterion, retaining the same native content at each selected address. Only the type-and-content comparison detects a formula replacing an equal-valued literal. We try the demonstrations in order. For each record containing a formula write, we try LibreOffice Calc and then Gnumeric 1.12.57. A concrete prediction comes from the first record and engine combination that reproduces both demonstrations on every annotated target and returns a readable, recalculated XLSX on the third input. On failure, the policy uses the structured-then-lookup record. On its remaining sheet-level deferrals, it tests row predicates, sorting, grouped summaries and same-sheet rewrites consistent with both demonstrations. This order was fixed on the 284 public development transfers before running the new rules on the 920 held-out transfers. Earlier policies had already been scored on these instructions. The fixed order therefore tests the new components retrospectively on previously studied benchmark tasks.

Instruction 57262 in the public split illustrates a formula edit hidden in the displayed values. Workbooks 1 and 2 replace literals in \texttt{T8:T10} by formulas while preserving their displayed results. On workbook 3, the quantities of the sixth item in these orders are now three, four, and five, each priced at 16. The remaining items cost 8, 0, and 8, respectively. Replaying the formulas gives 56, 64, and 88 and reproduces all nine values in \texttt{T7:T15}. In these three input--answer pairs no cell outside the target changed its literal or formula. Existing profit formulas recalculated from the new totals. Both the display-only record with the same two engines and the earlier structured-then-lookup rule give an incorrect projection.

\begin{table*}[t]
\centering
\small
\begin{tabular}{@{}lrrrrrr@{}}
\toprule
& \multicolumn{3}{c}{Development (284 transfers)} & \multicolumn{3}{c}{Held out (920 transfers)} \\
\cmidrule(lr){2-4}\cmidrule(l){5-7}
Policy & Exact & Wrong & No output & Exact & Wrong & No output \\
\midrule
First workbook, original record & 122 & 156 & 6 & 398 & 497 & 25 \\
One example, native and row rules only & 154 & 13 & 117 & 537 & 54 & 329 \\
One example, with original record as fallback & 162 & 120 & 2 & 569 & 346 & 5 \\
\midrule
Display-only native log & 168 & 26 & 90 & 541 & 109 & 270 \\
One demonstration at the native stage & 178 & 26 & 80 & 594 & 101 & 225 \\
Calc only at the native stage & 177 & 22 & 85 & 577 & 93 & 250 \\
Gnumeric only at the native stage & 153 & 24 & 107 & 476 & 103 & 341 \\
Two demonstrations, both engines & 177 & 22 & 85 & 578 & 92 & 250 \\
\midrule
Structured rules & 130 & 12 & 142 & 404 & 63 & 453 \\
Flexible lookup & 132 & 26 & 126 & 422 & 114 & 384 \\
Structured, then lookup & 137 & 24 & 123 & 427 & 114 & 379 \\
Shared row program after structured and lookup & 146 & 28 & 110 & 449 & 117 & 354 \\
Typed record followed by structured and lookup & 168 & 18 & 98 & 556 & 89 & 275 \\
\bottomrule
\end{tabular}
\caption{Native workbook controls. The middle block varies the formula recorder, its examples or its execution engine while keeping the two-example fallback rules fixed.}
\label{tab:native-replay-controls}
\end{table*}

\paragraph{What the second example tests.}
The complete one-demonstration comparator tries a typed native record, then a same-sheet program inferred from workbook 1 alone, then the first-workbook formula or literal record. The selective version omits that final fallback. The single-example row control uses the same operation families and search bounds as the two-example control and was added after the primary row evaluation. With downstream two-example fallbacks fixed, the one-example native stage proposes only the first record and checks it on that example. The two-example native stage may take either record and requires it to pass both checks (Table~\ref{tab:native-replay-controls}). These controls change both the records available at this stage and the evidence required to use them. On the 204 sheet-level deferrals of structured rules followed by lookup, the same row search returned 17 exact and 13 wrong outputs from one example, versus 22 exact and three wrong from both. This subgroup is defined by the two-example policy. At 670 attempts, the one-example policy, ranked by its Laplace-smoothed development accuracy within operation source and task type, made 122.9 errors in expectation under uniform tie breaking. All tie orders yielded 102--125 errors, compared with 92 for the two-demonstration policy. Across all transfers, the difference against the complete one-demonstration comparator was nine exact outputs (95\% interval $[-10,29]$) and 254 fewer errors (95\% interval $[219,291]$).

We scored every newly proposed native or row result from its recalculated XLSX, reusing the recorded executions for the earlier fallback. The historical Gnumeric runs used a fixed UTC date of November 23, 2026. The two-engine native comparison used the host clock in UTC. The display-only and typed controls used identical engine settings. Recording types and contents gained 37 exact transfers over the display-only control (95\% paired interval $[21,54]$) and removed 17 errors. As a post hoc check against copying a demonstrated output, we identified the 881 transfers where the complete target differed from both demonstration targets. On these transfers the complete policy returned 552 exact and 92 wrong, compared with 403 exact and 114 wrong for structured-then-lookup. Intervals for the new policies resample 460 whole instructions with replacement 5,000 times, keeping both directions together.

\subsection{Blinded Generation on Official Workbook Instructions}
\label{app:generated-test}
\begin{table*}[t]
\centering
\small
\begin{tabular}{@{}lrrrrrrrrr@{}}
\toprule
& \multicolumn{3}{c}{Initial (36)} & \multicolumn{3}{c}{Confirmation (72)} & \multicolumn{3}{c}{All (108)} \\
\cmidrule(lr){2-4}\cmidrule(lr){5-7}\cmidrule(l){8-10}
Policy & Exact & Wrong & Held & Exact & Wrong & Held & Exact & Wrong & Held \\
\midrule
Previous structured and lookup rules & 16 & 8 & 12 & 31 & 11 & 30 & 47 & 19 & 42 \\
Full native pipeline & 21 & 6 & 9 & 42 & 7 & 23 & 63 & 13 & 32 \\
Generated program & 30 & 6 & 0 & 68 & 4 & 0 & 98 & 10 & 0 \\
Require both demonstrations, else native & 28 & 3 & 5 & 65 & 2 & 5 & 93 & 5 & 10 \\
Require either demonstration, else native & 30 & 5 & 1 & 68 & 2 & 2 & 98 & 7 & 3 \\
Allow observed source changes, else native & 29 & 3 & 4 & 69 & 1 & 2 & 98 & 4 & 6 \\
\bottomrule
\end{tabular}
\caption{Third-workbook transfer on 108 distinct instructions (36 initial, 72 confirmation). Generated-program policies use the same frozen program per instruction. The three verification policies share the native fallback.}
\label{tab:generated-test}
\end{table*}

We ordered the 460 eligible instruction IDs by a fixed hash and used the first 36 for the initial study. Before inspecting their test outcomes we specified the next 72 as a disjoint confirmation. We used only the direction with workbooks 1 and 2 as demonstrations and workbook 3 as test. Three Codex coding sessions processed the 36 instructions in each block in batches of 12. They received the wording, annotated target, default sheet, and the two complete worked examples. They could inspect the complete demonstration files, including formula text, and use Python to test programs on the two examples. The third input and its completed workbook were withheld throughout synthesis. The frozen program received cached values on the third input. We wrote the predicted annotated values into an XLSX file and reopened it for scoring. Table~\ref{tab:generated-test} reports the initial 36 instructions, the 72 confirmation instructions and the pooled results. Generating and debugging a task-specific program adds computation per instruction. Each verification comparison reuses exactly the same programs. Prior model exposure to these public instructions is unknown.

\paragraph{Checking a worked example that contains other edits.}
A program can disagree with a completed workbook because another source cell changed between the original input and the completed file. During initial synthesis, before test scoring, we specified one extra check for this situation. We search corresponding non-target cells on worksheets present in the same order. We admit one to eight replacements between nonempty, nonformula scalar values of the same broad type, excluding sheets whose names mark desired, expected or solution outputs. We apply all eligible replacements at once to the original demonstration input and rerun the frozen operation. We accept the retest only if its entire target projection matches. We never adjust the test input. The workbook records the changed cells but does not establish their temporal order.

On the 72 confirmation instructions this retest gained four exact outputs over requiring both unmodified examples ($95\%$ paired instruction-bootstrap interval $[1,8]$, 10,000 resamples), retaining all 65 earlier exact outputs. Requiring only one original demonstration gave 68 exact and two wrong, compared with 69 exact and one wrong for the retest. For example, SpreadsheetBench instruction 55976 asks for four counts of positive survey responses. In the first worked pair, cell \texttt{F4} lists question 2 in the input and question 3 in the answer. The response to question 2 is negative and the response to question 3 is positive. Replacing the category entry before recomputing its count accounted for the demonstrated total of two in \texttt{F25}. The program used the assignments in the third input as supplied. Across all 108 instructions, the retest gained five exact outputs over checking both original demonstrations ($95\%$ interval $[0,10]$).

\paragraph{A second set of programs for the same worked examples.}
Before seeing confirmation scores we assigned the first 36 of the 72 instructions to three further coding sessions with the same two examples. The two sets of programs recovered 33 and 34 exact outputs with three and two wrong, respectively. Ranking their executable outputs by the number of demonstrations reproduced yielded 34 exact and two wrong for either tie order. Requiring agreement among the programs that passed both demonstrations, with native fallback on disagreement or absence, gave 31 exact, one wrong and four withheld. Giving priority to the first verified program produced the same counts. On this subset, choosing by demonstration fit matched the better of the two sets of programs.
\section{Arithmetic Programs and Revisions}
\label{app:arithmetic}

\paragraph{Candidates and simulated answers.}
For each SVAMP problem \citep{patel2021svamp} the solver receives the original answer and the alignment of quantities to program inputs. We trained a linear classifier to rank equation templates from the problem text on 3,138 examples from MAWPS and ASDiv \citep{koncel2016mawps,miao2020asdiv}. Candidates include training equation templates and short expressions with up to two operations over distinct fields. A program must reproduce the original scalar within $10^{-4}$ absolute or $10^{-9}$ relative tolerance. The policy selects the highest-ranked matching expression and retains the confirmed scalar when none matches. At evaluation we increase each quantity by one in turn and score predictions by exact rational execution. This gives 2,822 defined revisions of 1,000 problems. The question inputs serve a different purpose. Each of eight hypothetical inputs increases every quantity by an amount between two and nine. A numerical question asks for the result on an input that separates the most candidate pairs. A yes/no question asks whether the leading expression gives the right value, choosing an input that divides the candidates as evenly as possible. Of 416 questions, the reference equation supplied 415 defined numerical replies. An undefined reply preserved the preceding record.

\begin{table}[ht]
\centering
\begin{tabular}{@{}lr@{}}
\toprule
Evidence and arithmetic candidate set & Exact / 1,000 \\
\midrule
Original answer, training templates & 808 \\
Original answer, shortest expression & 838 \\
Original answer, expanded grammar & 841 \\
\midrule
Yes/no reply & 932 \\
Numerical reply, random input & 977.5 \\
Numerical reply, random separating input & 980.4 \\
Numerical reply, largest disagreement & 984 \\
\bottomrule
\end{tabular}
\caption{SVAMP problems answered correctly on every defined single-quantity revision. Random-input rows give expected counts over the choice of question.}
\label{tab:svamp}
\end{table}

Uniform choice among the eight inputs yielded a separating question on 404.5 problems in expectation. Restricting the choice to separating inputs and maximizing disagreement both triggered questions on the same 416 problems (Table~\ref{tab:svamp}). Maximizing disagreement added 0.36 percentage points over random choice (95\% interval $[0.17,0.56]$, resampling groups with identical problem bodies). Choosing the shortest surviving expression after numerical confirmation also recovered 984 problems. Fourteen of the remaining 16 lacked a candidate that fit the original answer. When each yes/no reply was flipped independently with probability 0.1, expected recovery fell to 89.57\%, compared with 93.2\% for correct replies and 84.1\% before clarification.

\paragraph{Robustness to other revisions.}
For each quantity we tested a change of $+2$ or $-1$. For each pair of quantities we tested all four sign combinations of unit changes. None of the 17,048 revisions duplicated a diagnostic input, and ten had an undefined reference. On the expanded test, 841 problems were exact on every defined revision without another example, 932 with a binary reply and 984 with a numerical reply. All three counts matched the original test. On the 172 problems whose text had cosine similarity below 0.8 to every training problem, the corresponding counts were 141, 162 and 170. On the expanded set of revisions, resampling 154 groups of similar problems gave a gain from numerical replies of 14.3 percentage points (95\% interval $[11.4,17.3]$).

\paragraph{Matching generated programs.}
Of 999 prompts in the published Program of Thoughts archive \citep{chen2023pot}, 941 matched the normalized question and ordered quantities. We mapped a numerical literal to an input field when it matched one field uniquely, kept unmatched constants fixed and excluded ambiguous bindings or unsupported syntax. This supported 27,822 of 28,230 sampled programs. Following the published solver, we took absolute values before plurality voting, reproducing the reported original prediction on all 935 interpretable ensembles. On the 941 matched problems, generated programs prompted 151 clarifications, compared with 394 under the arithmetic grammar (Table~\ref{tab:svamp-pools}). Applying the published absolute-value transformation made every candidate output nonnegative. On seven previously exact problems, a negative reference answer on the hypothetical input therefore ruled out the entire candidate pool. A subsequent control kept the checked pool when the reply had no support. This raised exact recovery from 908 to 915, with 15 repairs and no regressions relative to the 900 original-answer recoveries. Returning the original scalar on the 59 unmatched SVAMP problems added no exact problems to either generated-program count.

\begin{table}[ht]
\centering
\begin{tabular}{@{}lrrrr@{}}
\toprule
Candidate source & Original & Yes/no & Value & Asked \\
\midrule
Generated programs & 900 & 908 & 908 & 151 \\
Arithmetic grammar & 792 & 877 & 928 & 394 \\
\bottomrule
\end{tabular}
\caption{Exact recovery on all defined revisions of 941 SVAMP problems, using the original answer alone or adding one simulated reply. Asked counts problems with a separating input.}
\label{tab:svamp-pools}
\end{table}

\section{SQL Programs and Clarification}
\label{app:sql}

\paragraph{Training and interventions.}
The training set contained 36,178 eligible questions from the official WikiSQL training split \citep{zhong2017seq2sql}. The component-wise compiler scores the output column, predicate count and filter arguments separately. The whole-program ranker scores these fields jointly against the request. Both enumerate a single projected column and one or two equality conditions. For 27 training questions the candidate set omitted the reference query, leaving 36,151 for whole-program training. A query must reproduce the original answer. In the absence of a compatible query, the compiler retains the confirmed value.

The 10,067 eligible test requests cover 3,866 distinct tables and each contributes two revised inputs. The fixed intervention removes alternating rows. For the stress intervention, we evaluate that deletion and one-row rotations of each individual column, selecting the input that maximizes disagreement among the compatible programs. Selecting the stress input uses the candidates' predictions only. The two interventions coincide on 1,194 requests. Counting each distinct request--intervention pair once gives 18,833 exact outputs out of 18,940 for the whole-program ranker and 18,389 for component-wise scoring. We compare the complete ordered projection, preserving duplicates, nulls and empty results. Intervals resample whole tables. The original test tables had previously been examined with the earlier compiler and stress protocol. Excluding tables whose contents also appeared in training or development changed the advantage of the 110-tree whole-program ranker over component-wise scoring from 2.21 to 2.18 percentage points (95\% interval $[1.94,2.43]$).

\begin{table}[ht]
\centering
\begin{tabular}{@{}lr@{}}
\toprule
Candidate scoring rule & Exact / 20,134 \\
\midrule
Uniform among compatible programs & 18,955.0 \\
Most frequent surviving output & 19,477 \\
Component-wise compiler & 19,581 \\
Linear whole-program ranker & 19,832 \\
Boosted whole-program ranker, 40 trees & 20,002 \\
Boosted whole-program ranker, 110 trees & 20,025 \\
\midrule
\quad Remove whole-query features & 19,732 \\
\quad Remove original-answer check & 18,373 \\
\quad Use ordinary training negatives only & 20,034 \\
\bottomrule
\end{tabular}
\caption{Exact outputs on two revised tables per WikiSQL request, without clarification. The uniform row is an expectation. The last three rows vary one component of the 110-tree ranker.}
\label{tab:ranked}
\end{table}

The 110-tree whole-program ranker corrected 485 outputs and lost 41 relative to component-wise scoring (Table~\ref{tab:ranked}). For 354 repaired outcomes the sole correction was adding a missing condition. Adding a condition can only remove rows, and both queries reproduced the complete original projection, including its length. They therefore selected the same rows before revision. Deleting rows preserves this agreement. All 354 corrections occurred on the stress revisions, which can also rotate a column independently of the others. WikiSQL supplies one snapshot per table and does not identify the frequency of such edits in practice.

\paragraph{Choosing a diagnostic table.}
Each diagnostic table has one to four rows, a different row count from either evaluation revision, and values sampled from source columns or perturbed at a predicate value. A full reply is the ordered result returned by the reference query on the diagnostic table. If it fits no candidate, the policy withholds the repair. Each method uses at most one reply for the original request, and reuses it on both revisions. With the component-wise compiler and a full reply, maximum disagreement gave 20,102 exact outcomes. At the same interruption rate, random input gave 19,823.5 in expectation and random separating input gave 20,059.7. For the 110-tree ranker, maximum disagreement and maximum output entropy both gave 20,122. Asking on the first input that separated the two leading queries, when available, gave 20,125.

\paragraph{Setting the question budget.}
For each request we subtract the score of the strongest rival that disagrees with the leading candidate on some diagnostic table from the score of the leading candidate. Requests with small margins have priority. We selected cutoffs on 5,383 development questions, excluding ties at the boundary. Development interruption limits of 1\%, 2\%, 5\% and 10\% produced 121, 210, 549 and 1,043 questions on test. Full replies from the reference query yielded 20,067, 20,093, 20,111 and 20,118 exact outcomes (Figure~\ref{fig:gate}). For the 2\% development budget, simulated 10\% independent flips reduced the gain from binary replies from 56 to 40.6 exact outputs in expectation. At the 10\% budget, noisy replies reduced the expected total to 20,020.6, below the starting 20,025. Interaction counts do not measure response time or systematic misunderstandings.

\section{Authorization in Language}
\label{app:authorization}\label{app:probes}

\paragraph{Fixed values and live queries.}
For 256 distinct WikiSQL question--table pairs, we issued two report requests with the same question and confirmed answer. One authorized a live computation. The other specified that the value approved in a closing record should remain fixed. Withdrawing a row import or a column shift changed the query result on every table. Six wording pairs supplied the instructions. The development cohort shared neither the question text nor the table contents with this test. The ordinary compiler saw the request, source question, original table and confirmed answer. A two-part compiler predicted whether the report should stay fixed or update with its source (the binding), and compiled the query separately. That query had to reproduce the original answer.

\begin{table}[ht]
\centering
\setlength{\tabcolsep}{2.2pt}
\begin{tabular}{@{}l@{\hspace{4pt}}rrr@{\hspace{6pt}}rrr@{}}
\toprule
& \multicolumn{3}{c}{GPT-5.4 mini} & \multicolumn{3}{c}{GPT-5.4 nano} \\
\cmidrule(lr){2-4}\cmidrule(lr){5-7}
Record & Exact & Wrong & Held & Exact & Wrong & Held \\
\midrule
Fixed value & 256 & 256 & 0 & 256 & 256 & 0 \\
Saved command & 268 & 181 & 63 & 291 & 151 & 70 \\
Ordinary binding & 258 & 180 & 74 & 287 & 154 & 71 \\
Predicted binding & 285 & 51 & 176 & 257 & 184 & 71 \\
Supplied binding & 473 & 0 & 39 & 466 & 1 & 45 \\
\bottomrule
\end{tabular}
\caption{Recovery on 256 tables with one fixed and one live report each. The last three rows hold each model's compiled query fixed and vary how the choice to freeze or update the report is made.}
\label{tab:report-binding}
\end{table}

Relative to the ordinary saved command, predicting the binding separately changed exact recovery by $+3.3$ points on mini (95\% interval $[-1.0,7.6]$) and $-6.6$ points on nano ($[-10.9,-2.1]$). Supplying the reference binding instead raised recovery by 40.0 and 34.2 points, respectively (Table~\ref{tab:report-binding}). These intervals resample tables with both requests together and condition on the six wording pairs. We reran the binding decision for all 512 requests per model at the ordinary compiler's 192-token limit, reusing the original query and ordinary-command decisions. An earlier 16-token cap had made 495 of 512 mini binding responses invalid.

\paragraph{New instructions on previously studied tables.}
A separate test paired 48 previously studied WikiSQL tables with 48 sets of three instructions prepared separately for this test. Each triple included one fixed, one live and one underspecified request. We fixed the wording and scoring before inference. A direct prompt named the three actions. The second prompt described the options in terms of what should happen if the source changed. Both required one choice. Each condition used one call per request in each of three cyclic option orders. Table~\ref{tab:families} reports the first order. Repeated orders give repeated observations of the same request. Open-weight models chose by next-token score in \texttt{llama.cpp}. Qwen2.5 used 4-bit weights \citep{qwen2024qwen25}. SmolLM2 360M and 1.7B used 8-bit and 4-bit weights, respectively \citep{benallal2025smollm}. Hosted models returned free text, with malformed responses counted as errors.

\begin{table}[ht]
\centering
\begin{tabular}{@{}lrrrr@{}}
\toprule
& \multicolumn{2}{c}{Explicit / 96} & \multicolumn{2}{c}{Unspecified / 48} \\
\cmidrule(lr){2-3}\cmidrule(l){4-5}
Model & Direct & Conseq. & Direct & Conseq. \\
\midrule
SmolLM2 360M & 46 & 32 & 4 & 21 \\
SmolLM2 1.7B & 47 & 48 & 6 & 1 \\
Qwen2.5 0.5B & 52 & 11 & 1 & 45 \\
Qwen2.5 1.5B & 58 & 54 & 1 & 0 \\
GPT-5.4 nano & 45 & 68 & 9 & 0 \\
GPT-5.4 mini & 60 & 82 & 1 & 1 \\
\bottomrule
\end{tabular}
\caption{Correct authorization decisions on new wording, using the first option order. Unspecified requests require clarification. The Conseq. prompt asks what should happen if the source changes.}
\label{tab:families}
\end{table}

Holding the compiled mini query fixed across both decoders and prompts, the consequence prompt raised correct revised values from 57 to 74 on the 96 explicit requests for mini ($+17.7$ points, 95\% interval $[10.4,26.0]$) and from 37 to 60 for nano ($+24.0$, $[14.6,33.3]$). A pair-level check requires both explicit requests on a table to succeed. Correct choices under the direct and consequence prompts were 14 and 34 of 48 pairs for mini, and 3 and 21 for nano. Correct revised values on both requests gave 11 and 26 pairs for mini, and 3 and 16 for nano. Executing the live query adds a possible source of error after choosing the authorized behavior. The intervals resample complete instruction triples. Qwen2.5 0.5B asked on 45 underspecified requests and 78 explicit requests. Under the consequence prompt, mini repeated its action on all three presentations of 107 of the 144 requests, compared with 47 for nano.

\end{document}